\pdfoutput=1
\documentclass[letterpaper, 10 pt, conference]{ieeeconf}  %

\IEEEoverridecommandlockouts                              %

\usepackage{graphicx}%
\usepackage{booktabs}
\usepackage{booktabs,multirow}
\usepackage{amssymb}
\usepackage{amsmath}
\usepackage{subcaption}

\title{\LARGE \bf
Tell Me What You See: AR-enhanced Quadruped Load-Aware Transportation System
}
\author{Qi Yin$^{1}$, Yuhai Wang$^{2}$, Xiaoli Zhang$^{1}$, Yang Ye$^{2}$, and Yangming Shi$^{1}$%
\thanks{$^{1}$Colorado School of Mines, USA. $^{2}$Northeastern University, USA.}%
\thanks{Emails: {\tt\footnotesize \{qi\_yin, xlzhang, yangming.shi\}@mines.edu},\newline
        {\tt\footnotesize \{wang.y77, y.ye\}@northeastern.edu}}%
}

\begin{document}

\maketitle
\thispagestyle{empty}
\pagestyle{empty}

\begin{abstract}

Quadruped robots are promising solutions for payload transportation tasks. However, varying oversized payloads could dynamically change the robot's geometric boundary and challenge existing payload navigation methods that assume a fixed robot footprint. To address this challenge, we propose an AR-enhanced load-aware quadruped transportation system in which a novel load-aware navigation policy is trained through reinforcement learning that uses the estimated geometry to autonomously navigate with payloads of varying shapes and sizes. In addition, we integrate human input into the robot's perception loop using a vision-language model (VLM) that uses the robot as a scale reference to estimate payload geometry for dealing with obstacle-dense scenarios. We conduct technical experiments and a user study to evaluate the effectiveness and performance of the proposed system. The results show that using the robot as a scale reference reduces VLM geometry estimation error by 16\% compared with estimation without a scale reference. In navigation experiments, our system achieves success rates of 86.7\% in the simulation environment and 95.0\% in the real-world setting within 5.0 and 3.3 percentage points of the ground-truth upper bound. A user study with 13 participants further demonstrates the feasibility of the proposed system with all 78 trials completed successfully, high usability (SUS = 83.1), and low workload (RTLX = 12.4).

\end{abstract}

\section{INTRODUCTION}
Payload transportation is a fundamental task in many real-world applications, such as industrial operations and material handling on construction sites. The stable locomotion and payload-carrying capabilities of quadruped robots make them a promising solution for material transportation in complex and unstructured environments \cite{unitree_go2}. However, existing studies have mainly focused on the effects of payload dynamics on locomotion, such as maintaining stable gaits under varying payload conditions \cite{chang2025robustnesslearningunknowndynamic,sombolestan2024adaptive,10924714,amanzadeh2024predictive,singh2024panospayloadawarenavigationoffroad}. The impacts of payloads on navigation strategies remain largely unexplored. When a payload extends beyond the robot's footprint, it changes the effective geometric boundary of the robot system, resulting in an irregular footprint. Existing navigation methods typically assume a fixed and compact robot footprint \cite{xu2025navrl,wellhausen2023artplanner,fu2022coupling,ren2025top,yao2025towards}, so they cannot adapt to payloads with different geometries. Different payload geometries can consequently require different navigation behaviors. For example, a longer longitudinal dimension requires a larger turning radius, whereas a wider lateral dimension may require additional rotation when traversing narrow spaces. Therefore, payload geometry information is an essential factor for adapting navigation policy to different payloads. However, payloads mounted on the robot's back lie within the blind spots of onboard cameras and LiDAR, making their geometry difficult for the robot to perceive directly.
\begin{figure}[t]
    \centering
    \includegraphics[width=\columnwidth]{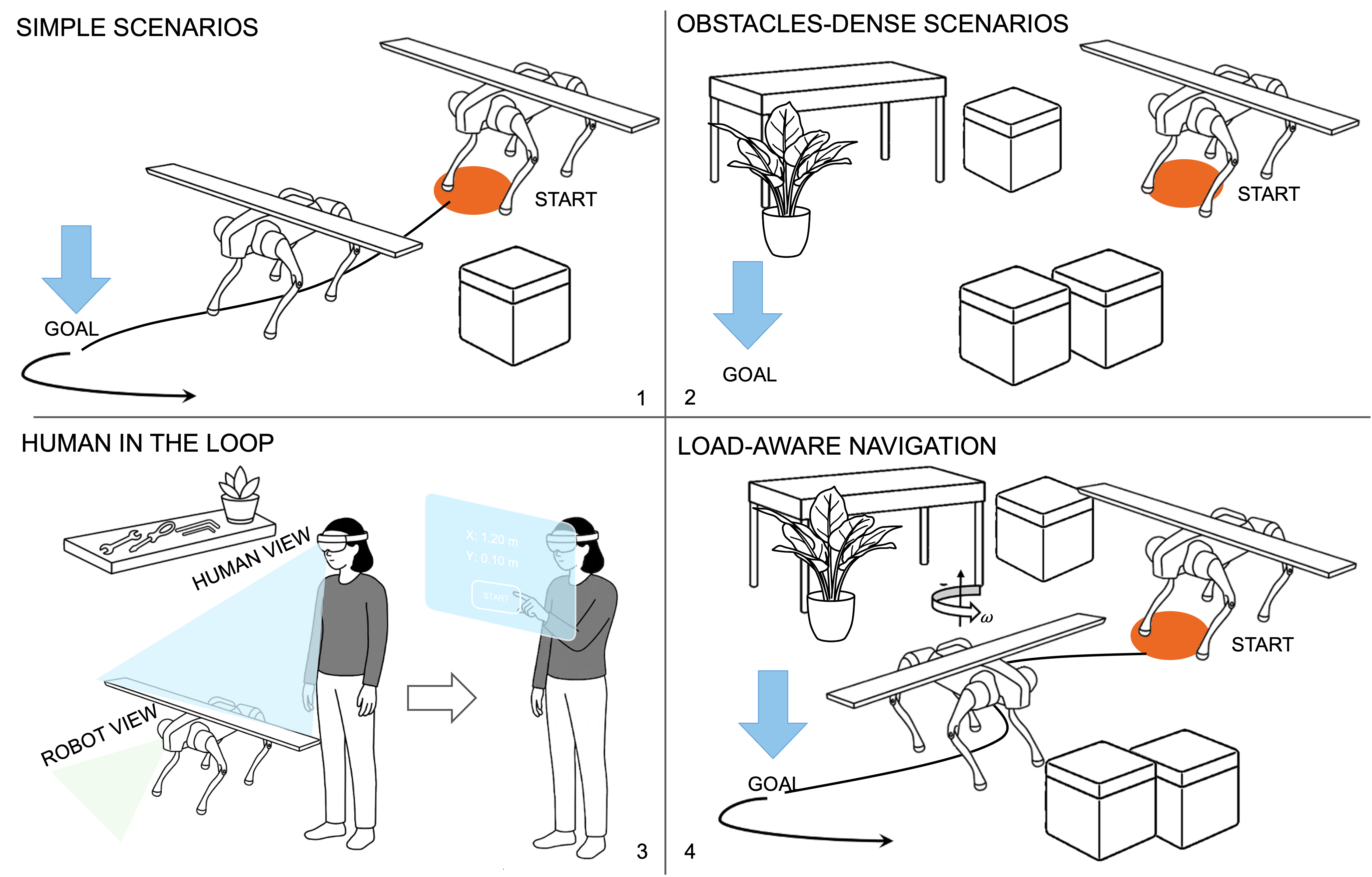}
    \caption{Overview of the system. (1) Simple scenarios: The robot safely navigates with a default payload size. (2) Obstacle-dense scenarios: Payload size becomes critical for collision-free navigation but is not directly observable by the robot itself. (3) Human-in-the-loop: The VLM estimates payload size from the user's view using the robot as a scale reference. (4) Load-aware navigation: The RL policy adjusts robot velocity and orientation based on the estimated size.}
    \label{fig:1}
\end{figure}

To address these limitations, we introduce an AR-enhanced load-aware quadruped transportation system. The proposed system consists of three modules, which are load-aware autonomous navigation, AR-based interaction, and VLM-based payload geometry estimation, as illustrated in Fig. \ref{fig:1}. We train a novel load-aware policy through reinforcement learning, enabling autonomous navigation with payloads of varying shapes and sizes. The policy takes a local obstacle map as input and is sensor-agnostic, supporting both 4D LiDAR and RGB-D cameras. To improve the robot's ability to handle obstacle-dense scenarios, the AR module lets users interact with the robot and capture payload images since human estimates of absolute geometric dimensions are imprecise and sensitive to viewing conditions \cite{holway1941determinants}. The user provides only visual observations, which the vision-language model (VLM) then uses to estimate the payload's geometric dimensions using the robot as a scale reference. Through wireless communication among the HoloLens 2, PC, and Go2, the system enables autonomous payload transportation without further user intervention. Our contributions of this proposed study are as follows:
\begin{itemize}
    \item We train a load-aware navigation policy that enables the robot to adapt its navigation strategy according to the geometry of the loaded payload.
    \item We design and develop an AR-based system that integrates a VLM estimation module, bringing the human into the loop as a complementary perception source to handle obstacle-dense scenarios.
    \item We conduct a user study with 13 participants to evaluate the system's usability, acceptance, and workload.
\end{itemize}

\section{RELATED WORKS}

\subsection{Load-Aware Locomotion and Navigation}
Payloads significantly affect quadruped locomotion, and existing studies address this through model-based adaptive control, online inertial parameter identification, and learning-based adaptation. For example, Sombolestan and Nguyen~\cite{sombolestan2024adaptive} compensate for payload disturbances using adaptive force control, Martinez et al.~\cite{10924714} identify unknown payload inertial parameters online on a Go1, and Chang et al.~\cite{chang2025robustnesslearningunknowndynamic} train an RL policy to infer and stabilize unknown dynamic payloads from proprioception. These studies focus on the dynamic effects of payloads on locomotion, while their impact on navigation, particularly when the payload extends far beyond the robot's footprint, remains underexplored. Existing planning-based and learning-based navigation methods typically assume a fixed, compact robot footprint~\cite{fu2022coupling,Yin_2026_CVPR,xu2025navrl}. Fu et al. \cite{fu2022coupling} keep the robot at a fixed clearance from obstacles via a distance-based penalty map and Xu et al. \cite{xu2025navrl} constrain the action space through a fixed safety shield. Oversized payloads enlarge and reshape the effective footprint of the robot, making this assumption no longer applicable.
\subsection{Augmented Reality in Human–Robot Collaboration}
AR enables users to interact with robots in a shared physical space and has been widely used in human-robot collaboration~\cite{suzuki2022augmented}. Existing work mainly uses AR as a command channel or a feedback channel. As a command channel, PRogramAR~\cite{ikeda2024programar} and EVE~\cite{wang2024eve} enable non-expert users to program robotic manipulators or collect demonstrations through AR interfaces. MRPoS~\cite{iglesius2026mrpos} enables users to specify navigation goals by combining spatial pointing with speech. As a feedback channel, AR overlays robot states, plans, and perception information onto the user's view to improve predictability and trust. Rosen et al.~\cite{rosen2019communicating} visualize planned manipulator trajectories through a mixed-reality headset, and ARROCH~\cite{chandan2021arroch} overlays planned paths of multiple mobile robots and allows users to provide feedback on these plans. However, human observations are rarely used as perceptual input to the robot. In this work, we additionally use AR as a perception channel, leveraging the user's viewpoint to provide complementary perception of the robot's blind spots.
\subsection{Vision-Language Models for Geometric Perception}
Human estimates of absolute dimensions are often affected by viewing conditions such as visual angle \cite{holway1941determinants}. Recent VLMs have been extended to spatial reasoning through training on synthetic 3D-annotated data~\cite{chen2024spatialvlm,cheng2024spatialrgpt,daxberger2025mm} or direct evaluation of spatial capabilities~\cite{yang2025thinking}. However, existing benchmarks show that VLMs perform better on relative spatial relationships than on absolute metric estimation~\cite{liao2024reasoning,yang2025thinking}, partly because monocular images lack inherent scale information. A common solution for monocular metric estimation is to use an object of known size as a scale reference \cite{criminisi2000single}. Our setting naturally provides such a reference: the robot has known, fixed dimensions and is visible together with the payload. We therefore use the robot as a scale reference in the VLM prompt for payload geometry estimation.

\section{SYSTEM FRAMEWORK}
\begin{figure*}[t]
    \centering
    \includegraphics[width=\textwidth]{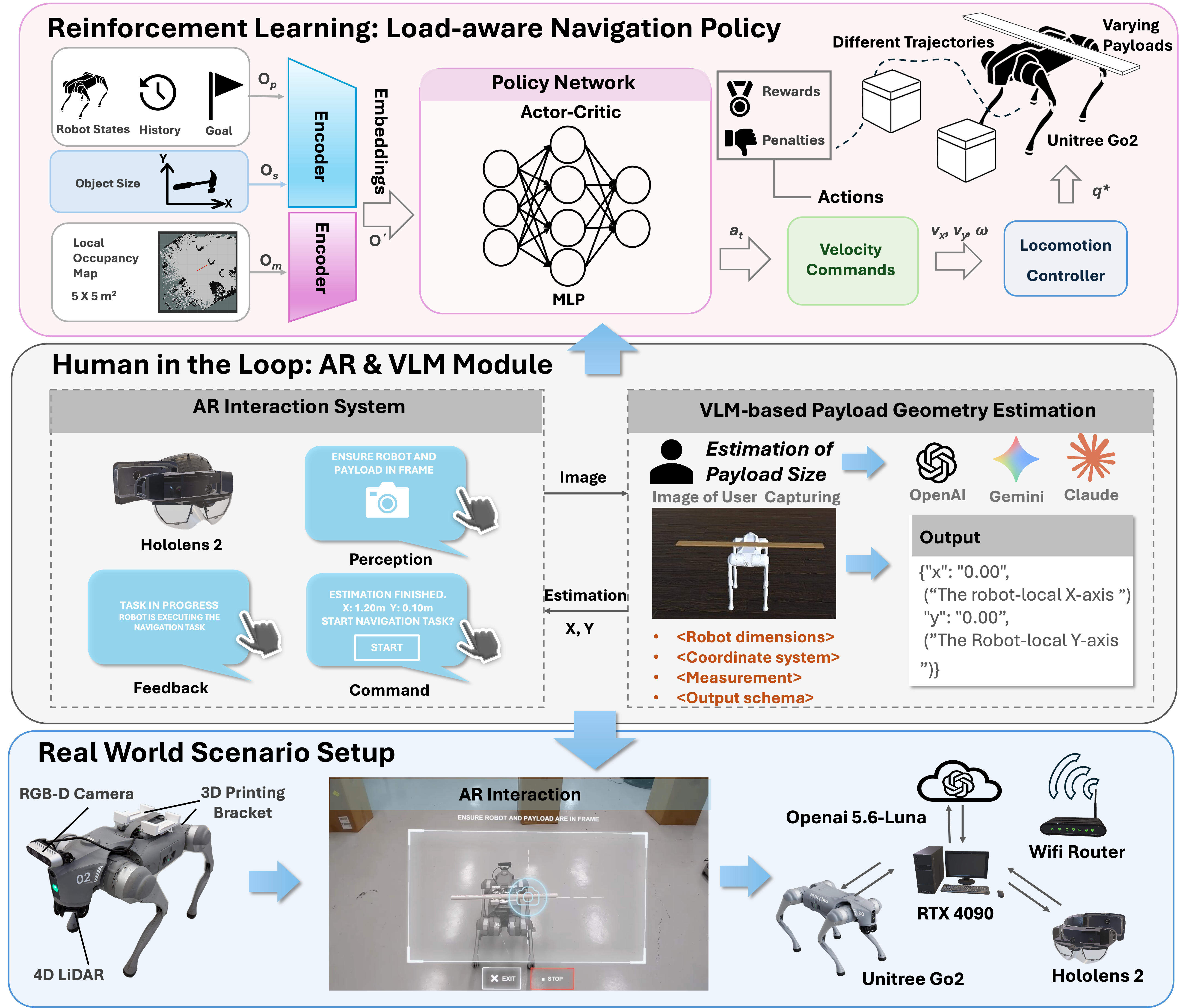}
    \caption{System framework. \textbf{Top:} Load-aware navigation policy, trained with reinforcement learning for autonomous navigation with varying payloads. \textbf{Middle:} The AR \& VLM module, where the AR serves as perception for robot's blind spot, and the VLM estimates payload geometry from user-captured images using the robot as a scale reference. \textbf{Bottom:} Real-world setup and wireless communication among the Go2, PC, HoloLens~2, and cloud-based VLM.}
    \label{fig:2}
\end{figure*}

The proposed payload transportation system is designed for autonomous payload transportation. The user first places the payload on a 3D-printed mount on the robot's back, and our load-aware navigation policy then autonomously navigates the robot conditioned on the default dimensions. For obstacle-dense scenarios, the user captures an image including both the robot and payload using the AR device -- HoloLens. The VLM-based payload geometry estimation module then analyzes the image, using the robot as a scale reference to estimate the payload dimensions. The user delivers commands through interactive AR buttons, while the AR interface provides real-time task status. The proposed system consists of three modules communicating through a wireless architecture, which are load-aware autonomous navigation, VLM-based payload geometry estimation, and AR-based interactions, as illustrated in Fig. \ref{fig:2}.

\subsection{Load-aware Navigation Policy}
We formulate load-aware navigation as a point-goal navigation problem: the robot must reach a goal $\mathbf{g} \in \mathbb{R}^2$ without collision while carrying a payload rigidly mounted on its back, whose geometry is characterized by $\mathbf{s} = (s_x, s_y)$, the payload extent along the robot's longitudinal and lateral axes. The policy observation $\mathbf{o} = (\mathbf{o}_p, \mathbf{o}_s, \mathbf{o}_m)$ consists of the proprioceptive state $\mathbf{o}_p$ (base linear and angular velocities over the past five frames, projected gravity, relative goal position, and previous action), the payload geometry $\mathbf{o}_s = \mathbf{s}$, and a local occupancy map $\mathbf{o}_m$ covering $[-2.5, 2.5]$~m around the robot at 0.05~m resolution ($100 \times 100$). The action $\mathbf{a} = (v_x, v_y, \omega)$ is a velocity command tracked by a pre-trained locomotion controller. The network adopts a dual-branch actor-critic architecture, in which an MLP encodes $(\mathbf{o}_p, \mathbf{o}_s)$ and a CNN encodes $\mathbf{o}_m$; the concatenated embeddings feed separate actor and critic heads, trained with PPO~\cite{schulman2017proximalpolicyoptimizationalgorithms}. The reward combines terminal and dense terms:
\begin{equation}
\begin{aligned}
r = {} & \underbrace{w_1 r_{\text{succ}} + w_2 r_{\text{timeout}} + w_3 r_{\text{robot}} + w_4 r_{\text{stuck}}}_{r_{\text{term}}} \\
     & + \underbrace{w_5 r_{\text{obj}} + w_6 r_{\text{vel}} + w_7 r_{\text{head}} + w_8 r_{\text{step}}}_{r_{\text{dense}}},
\end{aligned}
\end{equation}
where the terminal terms reward goal reaching:
\begin{equation}
\begin{aligned}
r_{\text{succ}} = \mathbb{I}\left(\lVert \mathbf{p}_{b}^{g,xy}\rVert_2 \le \delta\right)
\end{aligned}
\end{equation}
where $\mathbf{p}_{b}^{g,xy}$ is the relative goal position in the robot body frame and $\delta$ is the goal tolerance and penalize timeout $r_{\text{timeout}}$, robot-body collision $r_{\text{robot}}$, and getting stuck: 
\begin{equation}
\begin{aligned}
r_{\text{stuck}}= \mathbb{I}\left(\lVert \mathbf{v}_{b}^{xy}\rVert_2 < v_{\text{th}} \wedge |\omega_b^z| < \omega_{\text{th}}\right)
\end{aligned}
\end{equation}
where $v_{\text{th}}$ and $\omega_{\text{th}}$ are the velocity thresholds below which the robot is considered stuck. The dense terms penalize payload--environment contact $r_{\text{obj}}$ and encourage velocity toward the goal:
\begin{equation}
\begin{aligned}
r_{\text{vel}}=\mathbf{v}^{xy}_b \cdot
\mathbf{p}^{g,xy}_b /
(\lVert \mathbf{p}^{g,xy}_b\rVert_2+\varepsilon)
\end{aligned}
\end{equation}
where $\mathbf{v}_b^{xy}$ is the robot's planar velocity. We also reward forward heading:
\begin{equation}
\begin{aligned}
r_{\text{head}} = \begin{cases} \dfrac{v^x_b}{\lVert \mathbf{v}^{xy}_b\rVert_2+\varepsilon}, & \lVert \mathbf{v}^{xy}_b\rVert_2 > 10^{-3}\\[6pt] 0, & \text{otherwise} \end{cases}
\end{aligned}
\end{equation}
where the zero branch avoids meaningless heading estimates when the robot is stationary. Finally, $r_{\text{step}}$ applies a constant per-step penalty to encourage efficient paths.

To enable the policy to learn progressively, we design a navigation curriculum in which the obstacle density increases linearly, and each robot advances or regresses through the curriculum levels $l_i$ based on its recent success rate $s_i$ :
\begin{equation}
\begin{aligned}
l_i' = \begin{cases} l_i + 1, & s_i \ge \tau_{\text{succ}} \\ l_i - 1, & s_i \le \tau_{\text{fail}} \\ l_i, & \tau_{\text{fail}} < s_i < \tau_{\text{succ}} \end{cases},
\end{aligned}
\end{equation}
where $\tau_{\text{succ}}$ and $\tau_{\text{fail}}$ denote the advancement and regression thresholds. Training runs in Isaac Lab~\cite{isaaclab} with 512 parallel Go2 robots for about 10 hours on a single RTX 4090, with payloads sampled from six shape categories of randomized size (up to 1.6~m). In simple environments with sparse obstacles, $\mathbf{s}$ is set to a default value. However, in obstacle-dense scenarios, accurate $\mathbf{s}$ is important for adapting navigation behavior and avoiding collisions. Since $\mathbf{s}$ cannot be directly observed by the robot at deployment, it is obtained through the human-in-the-loop pipeline described in the following two subsections.
\subsection{AR-Based Interaction}
The AR interaction is intentionally designed for minimal but meaningful human involvement, focusing user input on tasks that cannot be reliably handled by the robot alone while automating the remaining processes to reduce unnecessary workload. Deployed on the HoloLens 2, the module therefore serves three roles: a perception channel for providing payload information unobservable to the robot, a command channel and a feedback channel for task control and robot monitoring. We employ a head-mounted display (HMD) to enable hands-free interaction for loading the payload, while aligning the camera view with the user's viewpoint. During each task, the interface guides the user to frame both the robot and payload within the camera view. After capturing an image, the user can inspect it and either retake or upload it. The user then confirms the estimated payload dimensions, starts the task through the AR interface, and monitors the robot status during navigation. Upon arrival at the goal and payload removal, the user can use the RETURN button to send the robot back to the starting point.

\subsection{VLM Payload Geometry Estimation}
The VLM-based payload geometry estimation module takes the user-uploaded image and a designed prompt as input and directly estimates the payload dimensions in the robot's local coordinate frame. The key idea is to use the robot itself as a scale reference, providing the absolute scale information unavailable from a monocular image. The prompt consists of four parts. First, the robot's physical dimensions (length: 0.70 m and width: 0.31 m) are provided as a scale reference. Second, the local coordinate frame is defined, with the X-axis pointing from the rear to the head and the Y-axis perpendicular to X across the robot's back. Third, the VLM is instructed to identify the robot and payload and estimate the payload's full extent along the X- and Y-axes using the visible robot dimensions as reference while accounting for perspective. Finally, the output is constrained to JSON format in meters with two decimal places. The module queries a cloud-based VLM via an API.

\subsection{System Architecture}
\begin{figure}[t]
    \centering
    \includegraphics[width=\columnwidth]{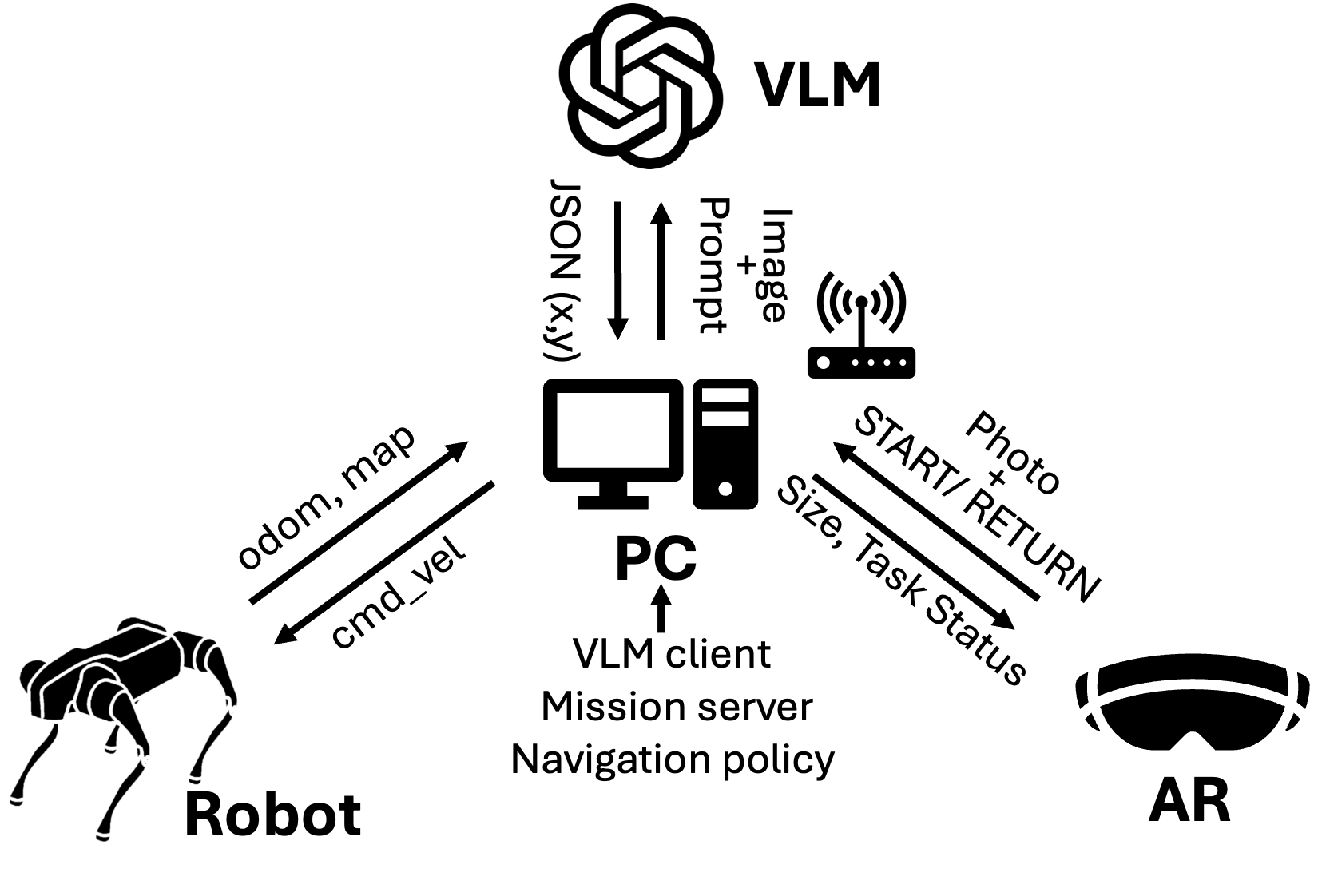}
    \caption{The wireless system architecture.}
    \label{fig:3}
\end{figure}

The overall system adopts a PC-centered wireless architecture, where the HoloLens 2, Go2, and cloud-based VLM communicate with the PC through three independent links, as shown in Fig. \ref{fig:3}. The PC runs three components: a VLM client for cloud API queries, a mission server for task state management, and a navigation policy for real-time inference. The HoloLens communicates with the PC via HTTP to upload image and START/RETURN commands and receive estimated dimensions and task status. The Jetson onboard the Go2 communicates with the PC via ROS 2, publishing odometry and local occupancy maps and receiving velocity commands generated by the navigation policy for execution by the Unitree low-level locomotion controller. For VLM estimation, the PC sends the image and prompt through a cloud API and receives the estimated dimensions.

\section{EXPERIMENT}
The technical experiments evaluate the two core modules of the proposed system. First, we evaluate the payload geometry estimation accuracy of different VLMs and compare with a baseline without a scale reference to validate the effectiveness of using the robot as a scale reference. Second, we compare with existing footprint-inflation methods in both simulation and real-world environments to evaluate the performance of our load-aware navigation policy.
\subsection{VLM Payload Geometry Estimation}
\begin{figure}[t]
    \centering
    \includegraphics[width=\columnwidth]{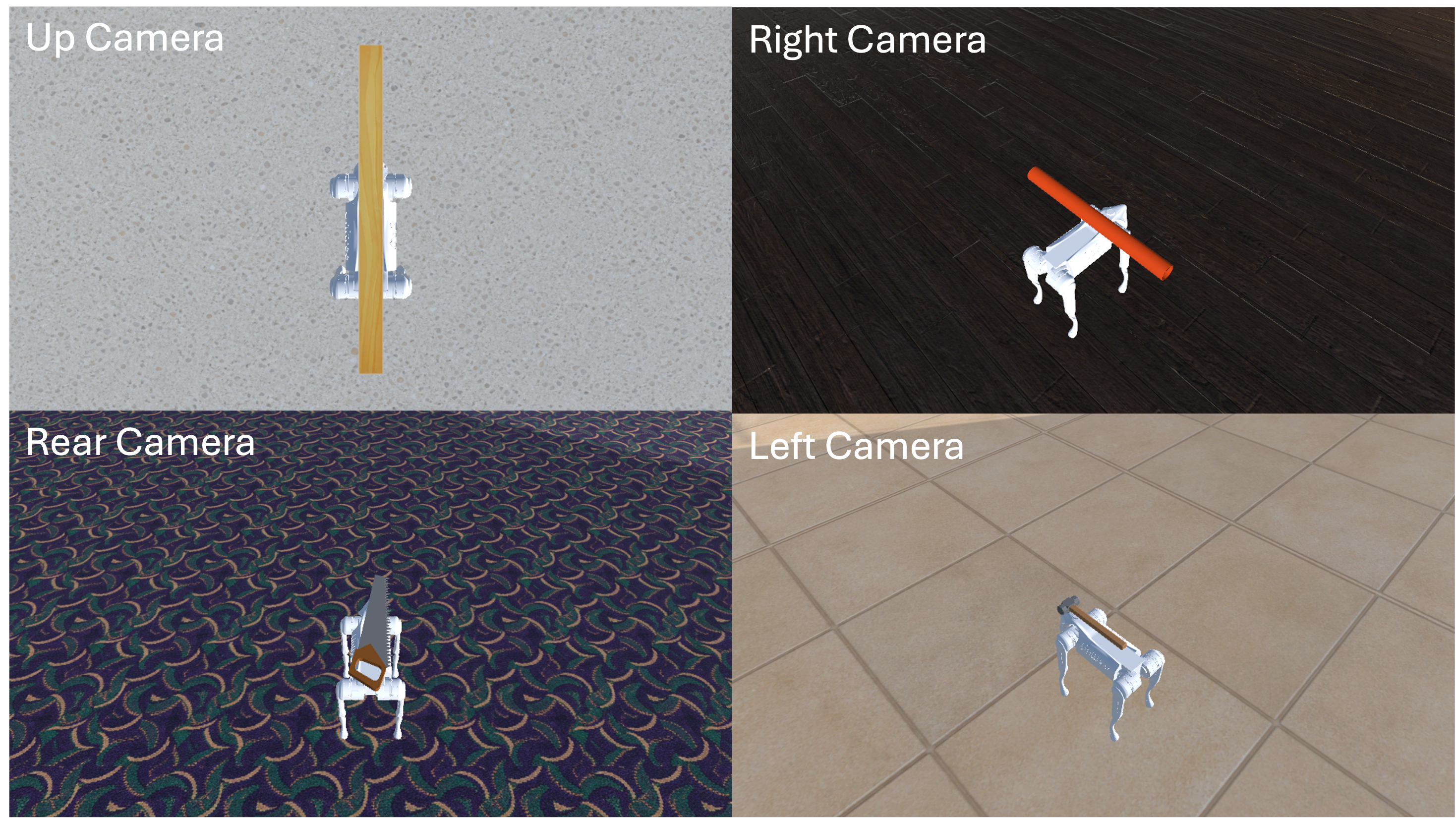}
    \caption{Examples of Go2 images with different payloads.}
    \label{fig:4}
\end{figure}

\textbf{Dataset.} We construct a dataset of 1,040 Unity images of a Unitree Go2 carrying 26 different payloads, covering 10 ground textures and four viewpoints, as shown in Fig. \ref{fig:4}. \textbf{Models.} Considering the moderate complexity of the task and the need for low response latency, we select three fast-response VLMs: Gemini 3.6 Flash, OpenAI 5.6 Luna, and Claude 4.8 Opus. All models use JSON-constrained outputs. We use OpenAI 5.6 Luna without the robot dimensions in the prompt as the no-scale-reference baseline, denoted as OpenAI 5.6 Luna*. \textbf{Metrics.} Success rate (\textbf{SR}) is the percentage of valid JSON outputs. Estimation errors along the X- and Y-axes are denoted as $\mathbf{Error}_x$ and $\mathbf{Error}_y$, with their sum denoted as $\mathbf{Error}$ (m). We also report the average response \textbf{Time} (s) per request.

\begin{table}[t]
\centering
\caption{Comparison of VLM back-ends for payload-size estimation.}
\label{tab:1}
\small
\setlength{\tabcolsep}{3pt}
\renewcommand{\arraystretch}{1.12}
\begin{tabular*}{\columnwidth}{@{\extracolsep{\fill}}l c ccc c@{}}
\toprule
\multirow{2}{*}{\textbf{VLM}} & \multirow{2}{*}{\textbf{SR (\%)}} & \multicolumn{3}{c}{\textbf{Estimation error (m)}} & \multirow{2}{*}{\textbf{Time (s)}} \\
\cmidrule(lr){3-5}
 & & \textbf{Error} & \textbf{Error$_x$} & \textbf{Error$_y$} & \\
\midrule
Gemini-3.6 Flash      & \textbf{100.00} & 0.23 & 0.14 & \textbf{0.09} & 15.60 \\
OpenAI-5.6 Luna       & \textbf{100.00} & \textbf{0.21} & \textbf{0.13} & \textbf{0.09} & 11.75 \\
Claude-4.8 Opus       & \phantom{0}99.81 & 0.35 & 0.19 & 0.16 & \phantom{0}\textbf{1.51} \\
OpenAI-5.6 Luna$^{*}$ & \textbf{100.00} & 0.25 & 0.14 & 0.12 & 11.20 \\
\bottomrule
\end{tabular*}
\end{table}

The results are shown in Table \ref{tab:1}. Claude 4.8 Opus fails to return valid outputs in two cases, while all other models achieve a 100\% SR. OpenAI 5.6 Luna achieves the lowest overall error (0.21 m), while Gemini 3.6 Flash shows comparable accuracy but requires about 4 s longer response time. Claude 4.8 Opus is the fastest (1.51 s) but has the largest error (0.35 m). Without the robot scale reference, Luna's error increases from 0.21 m to 0.25 m, mainly along the Y-axis (0.09 to 0.12 m), where the payload extends most beyond the robot and provides fewer scale cues. Considering both accuracy and latency, we deploy Luna in our system.

\subsection{Load-Aware Navigation Performance}
\begin{figure}[t]
    \centering
    \includegraphics[width=\columnwidth]{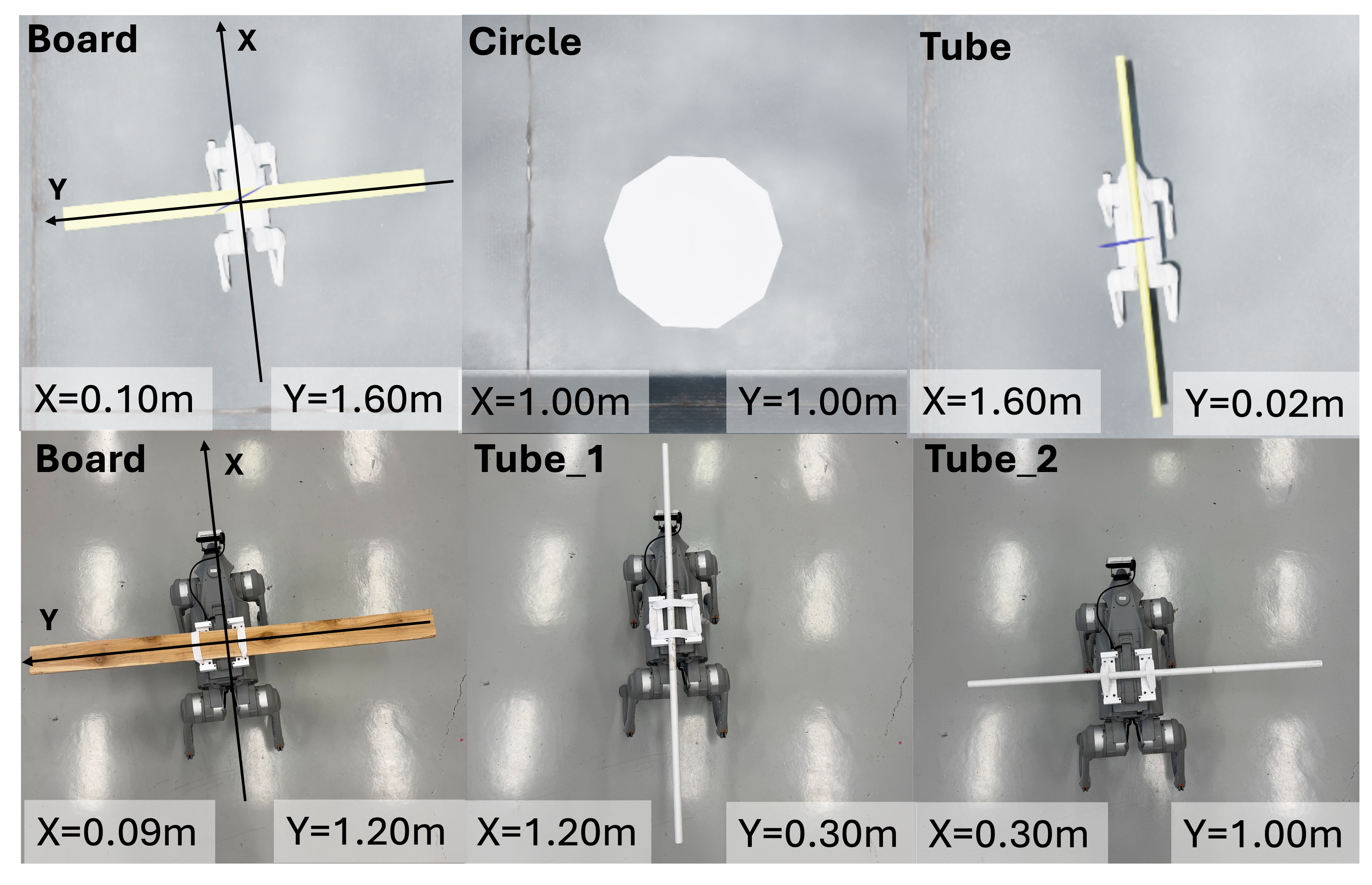}
    \caption{Payloads used in the navigation experiments.}
    \label{fig:5}
\end{figure}

\textbf{Setup.} We evaluate navigation performance in simulation and real-world settings. In simulation, we build a warehouse environment with randomly placed obstacles, where the local occupancy map is constructed from an onboard RGB-D camera. In the real world, we use a cluttered laboratory environment, where the occupancy map is constructed from the onboard LiDAR. Each method is evaluated over 20 trials per payload category. The payloads used in the experiments and their dimensions are shown in Fig. \ref{fig:5}. \textbf{Baselines.} We compare four methods: 1)~\textbf{VP-Nav}~\cite{fu2022coupling}, a planning-based method using occupancy map inflation and an obstacle distance map; 2)~\textbf{NavRL}~\cite{xu2025navrl}, an RL-based method using safety rewards and an action safety shield; 3)~\textbf{LOADNav (GT)}, our load-aware policy using the ground-truth payload size as input; and 4)~\textbf{VLMLOADNav}, our full method using the VLM-estimated payload size. \textbf{Metrics.} 1)~\textbf{Success Rate (SR)}, the percentage of trials in which the robot reaches within 0.5~m of the goal; 2)~\textbf{Average Collisions (AC)}, the average number of collisions including the robot body and the payload per successful trial; 3)~\textbf{Average Velocity (AV)}, the average linear velocity over successes.

\begin{figure}[h]
    \centering
    \includegraphics[width=\columnwidth]{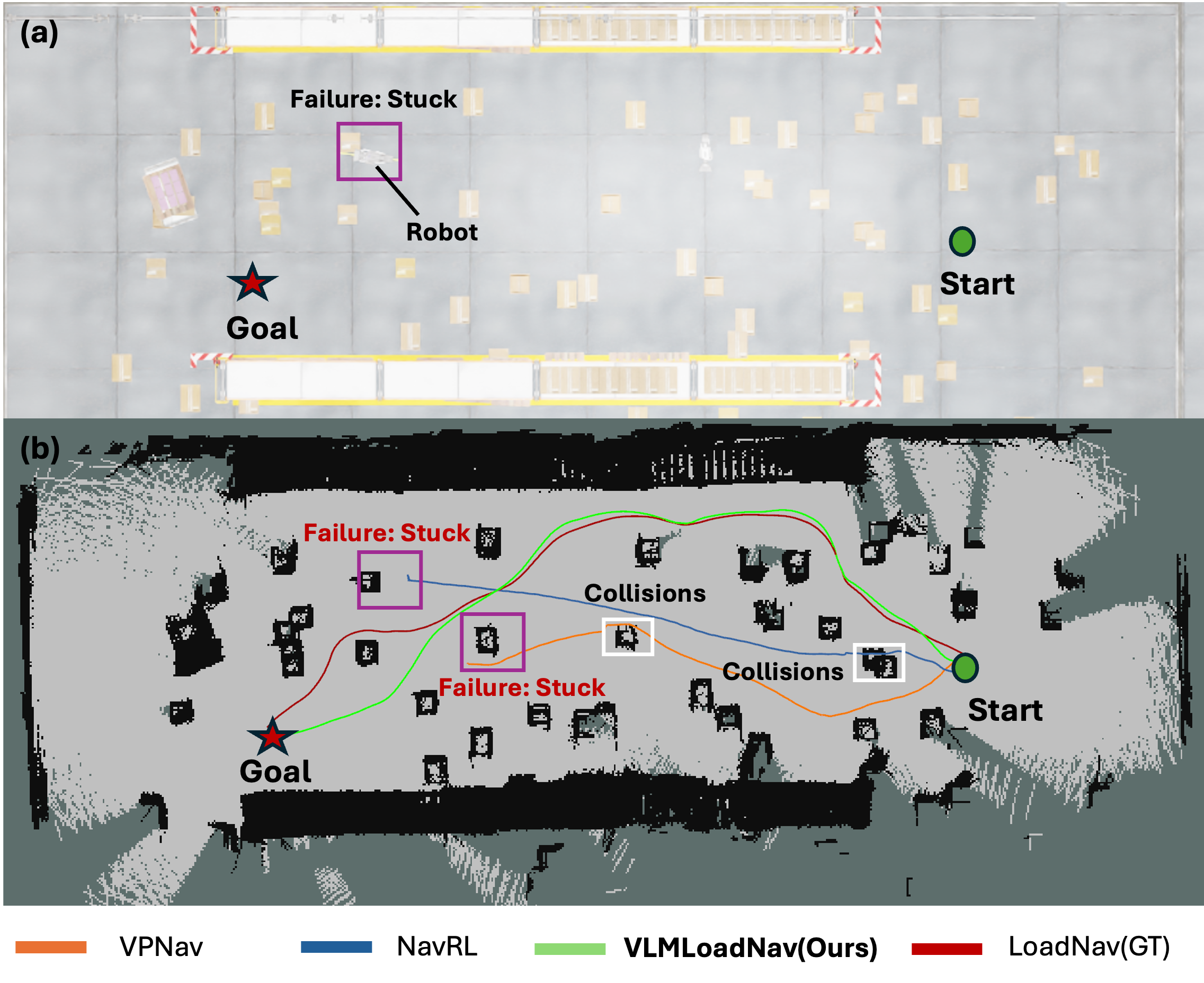}
    \caption{Representative simulation trajectories with the tube payload ($1.60 \times 0.02$~m). (a)~Warehouse scene with 100 obstacles. (b)~Trajectories of VP-Nav, NavRL, VLMLOADNav, and LOADNav (GT). White boxes indicate collisions, and purple boxes indicate stuck failures.}
    \label{fig:8}
\end{figure}

\textbf{The results of the simulation.} As shown in Table \ref{tab:2}, the two footprint-inflation methods struggle with large payloads. VP-Nav and NavRL achieve average success rates of only 41.7\% and 30.0\%, with average velocities of 0.71 and 0.47 m/s, respectively. Simply increasing the inflation radius does not improve performance: when VP-Nav's inflation radius is increased to cover the payload size, its SR drops from 41.7\% to 26.7\%, as few traversable paths remain. Fig. \ref{fig:8} illustrates the failure cases using the $1.60 \times 0.02$~m tube payload as an example. Both VP-Nav and NavRL frequently collide with obstacles and eventually become stuck. In contrast, VLMLOADNav and LOADNav (GT) adjust their trajectories and orientations to avoid obstacles. VLMLOADNav achieves an 86.7\% success rate, 0.23 collisions per successful trial, and an average velocity of 1.18 m/s. The higher Tube collision count of LOADNav (GT) (0.60 vs. 0.33) results from eight repeated contacts with the same obstacle in a single trial. Compared with the upper-bound LOADNav (GT), its success rate is only 5.0 percentage points lower while maintaining a comparable velocity. These results show that conditioning the policy on payload dimensions enables payload-dependent navigation behaviors. For example, when carrying a board, the robot turns sideways to pass through narrow spaces. The VLM estimates are sufficiently accurate to retain most of this navigation advantage.

\begin{table}[t]
\centering
\caption{Navigation Performance Comparison with Baselines in Simulation.}
\label{tab:2}

\scriptsize
\setlength{\tabcolsep}{2.5pt}
\renewcommand{\arraystretch}{1.3}

\begin{tabular}{l ccc ccc ccc ccc}
\toprule

\textbf{Method}
& \multicolumn{3}{c}{VP-Nav\cite{fu2022coupling}}
& \multicolumn{3}{c}{NavRL\cite{xu2025navrl}}
& \multicolumn{3}{c}{\textbf{VLMLOADNav}}
& \multicolumn{3}{c}{LOADNav (GT)} \\

\cmidrule(lr){2-4}
\cmidrule(lr){5-7}
\cmidrule(lr){8-10}
\cmidrule(lr){11-13}

& SR$\uparrow$ & AC$\downarrow$ & AV$\uparrow$
& SR$\uparrow$ & AC$\downarrow$ & AV$\uparrow$
& SR$\uparrow$ & AC$\downarrow$ & AV$\uparrow$
& SR$\uparrow$ & AC$\downarrow$ & AV$\uparrow$ \\

\midrule

\textbf{Board}
& 20.0 & 1.50 & 0.82
& 30.0 & 0.33 & 0.48
& \underline{80.0} & \underline{0.25} & \underline{1.14}
& \textbf{85.0} & \textbf{0.24} & \textbf{1.17} \\

\textbf{Circle}
& 55.0 & 0.91 & 0.64
& 50.0 & \underline{0.60} & 0.45
& \textbf{90.0} & \textbf{0.11} & \textbf{1.21}
& \textbf{90.0} & \textbf{0.11} & \underline{1.18} \\

\textbf{Tube}
& 50.0 & 1.20 & 0.68
& 10.0 & 1.50 & 0.49
& \underline{90.0} & \textbf{0.33} & \textbf{1.18}
& \textbf{100.0} & \underline{0.60} & \underline{1.17} \\

\midrule

\textbf{Average}
& 41.7 & 1.20 & 0.71
& 30.0 & 0.81 & 0.47
& \underline{86.7} & \textbf{0.23} & \textbf{1.18}
& \textbf{91.7} & \underline{0.32} & \underline{1.17} \\

\bottomrule
\end{tabular}

\end{table}

\textbf{The result of real-world.} The real-world results are shown in Table \ref{tab:3}. For VLMLOADNav, the payload dimensions are estimated through the complete VLM-based Payload Geometry Estimation pipeline using images captured with the HoloLens 2. NavRL is excluded due to the lack of a real-world Go2 ROS 2 deployment pipeline. VP-Nav remains limited by its fixed footprint inflation, achieving an average success rate of 45.0\% with 1.25 collisions per successful trial. In contrast, VLMLOADNav achieves a 95\% success rate, 0.11 collisions per successful trial, and an average velocity of 0.62 m/s, only 3.3 percentage points below LOADNav (GT) in success rate. Both methods record two collisions with the Board, while VLMLOADNav achieves 95\% or higher success rates for both Tube payloads. Consistent with simulation, the policy exhibits clear load-aware behaviors in the real world, such as turning sideways to pass through narrow spaces when carrying the Board and Tube\_2 payloads. The small gap between VLMLOADNav and the ground-truth upper bound indicates that VLM estimates from user-captured images are sufficient to support load-aware navigation in real-world.

\begin{table}[t]
\centering
\caption{Navigation Performance Comparison with Baselines in Real-world.}
\label{tab:3}

\footnotesize
\setlength{\tabcolsep}{3.2pt}
\renewcommand{\arraystretch}{1.35}

\begin{tabular}{l ccc ccc ccc}
\toprule

\textbf{Method}
& \multicolumn{3}{c}{VP-Nav\cite{fu2022coupling}}
& \multicolumn{3}{c}{\textbf{VLMLOADNav}}
& \multicolumn{3}{c}{LOADNav (GT)} \\

\cmidrule(lr){2-4}
\cmidrule(lr){5-7}
\cmidrule(lr){8-10}

& SR$\uparrow$ & AC$\downarrow$ & AV$\uparrow$
& SR$\uparrow$ & AC$\downarrow$ & AV$\uparrow$
& SR$\uparrow$ & AC$\downarrow$ & AV$\uparrow$ \\

\midrule

\textbf{Board}
& 30.00 & 2.00 & 0.55
& \underline{90.00} & \textbf{0.11} & \textbf{0.62}
& \textbf{95.00} & \textbf{0.11} & \underline{0.57} \\

\textbf{Tube\_1}
& 55.00 & 0.55 & 0.54
& \underline{95.00} & \underline{0.11} & \underline{0.61}
& \textbf{100.00} & \textbf{0.00} & \textbf{0.64} \\

\textbf{Tube\_2}
& 50.00 & 1.20 & 0.57
& \textbf{100.00} & \underline{0.10} & \textbf{0.62}
& \textbf{100.00} & \textbf{0.00} & \underline{0.61} \\

\midrule

\textbf{Average}
& 45.00 & 1.25 & 0.55
& \underline{95.00} & \underline{0.11} & \textbf{0.62}
& \textbf{98.33} & \textbf{0.04} & \underline{0.61} \\

\bottomrule
\end{tabular}

\end{table}
\section{USER STUDY}
In this section, we conduct a single-condition user study with non-expert users to evaluate the complete system. The study addresses two questions: (\textbf{RQ1}) Can users independently complete the full transportation workflow with minimal training? (\textbf{RQ2}) How do users perceive the system in terms of workload, usability, and acceptance?
\subsection{Participants}
We recruited 13 participants (P01–P13; 4 female, 9 male; aged 20–39, M = 28.1, SD = 5.0), as summarized in Table \ref{tab:4}. Participants had limited prior experience with AR headsets (M = 2.7 on a 1–7 scale) and robots (M = 3.1). In addition, a usage-frequency question showed that nine participants had never used an AR headset, and seven had never operated a robot. Before the study, they reported moderate comfort with being near a moving robot (M = 5.4) and varied levels of trust in autonomous systems (M = 4.9, SD = 1.9, range = 1–7).

\begin{table}[t]
\centering
\footnotesize
\setlength{\tabcolsep}{2.5pt}
\renewcommand{\arraystretch}{1.1}
\caption{Participant demographics and per-participant task performance ($N=13$; 4 female, 9 male).}
\label{tab:4}
\begin{tabular}{@{}l c c c c c c c c c@{}}
\toprule
\multirow{2}{*}{\textbf{ID}} & \multirow{2}{*}{\textbf{Age/Sex}} & \textbf{Exp.} &
\multirow{2}{*}{\textbf{Cmf}} & \multirow{2}{*}{\textbf{Trs}} &
\multirow{2}{*}{\shortstack{\textbf{Err}\\(m)}} &
\multirow{2}{*}{\shortstack{\textbf{Err$_x$/Err$_y$}\\(m)}} &
\multirow{2}{*}{\textbf{SR}} & \multirow{2}{*}{\textbf{CT}} &
\multirow{2}{*}{\shortstack{\textbf{Time}\\(min)}} \\
\cmidrule(lr){3-3}
 & & AR/Rob & & & & & & & \\
\midrule
P01 & 28/M & 2/3 & 6 & 7 & 0.20 & 0.10/0.10 & 6/6 & 1 & 15.9 \\
P02 & 29/M & 2/2 & 5 & 6 & 0.20 & 0.12/0.08 & 6/6 & 0 & 16.0 \\
P03 & 25/M & 1/1 & 4 & 4 & 0.14 & 0.09/0.05 & 6/6 & 0 & 16.1 \\
P04 & 28/F & 4/2 & 6 & 5 & 0.17 & 0.09/0.08 & 6/6 & 2 & 20.0 \\
P05 & 35/M & 1/1 & 4 & 5 & 0.23 & 0.13/0.10 & 6/6 & 1 & 14.9 \\
P06 & 26/F & 1/3 & 6 & 5 & 0.13 & 0.07/0.07 & 6/6 & 3 & 12.5 \\
P07 & 20/F & 5/6 & 7 & 7 & 0.16 & 0.10/0.05 & 6/6 & 2 & 11.1 \\
P08 & 22/M & 1/1 & 5 & 1 & 0.11 & 0.06/0.05 & 6/6 & 0 & 10.5 \\
P09 & 31/M & 6/2 & 5 & 5 & 0.23 & 0.10/0.14 & 6/6 & 0 & \phantom{0}9.5 \\
P10 & 25/F & 4/3 & 7 & 7 & 0.14 & 0.10/0.04 & 6/6 & 0 & 13.5 \\
P11 & 29/M & 2/6 & 6 & 6 & 0.11 & 0.04/0.07 & 6/6 & 0 & 12.3 \\
P12 & 39/M & 3/3 & 4 & 4 & 0.17 & 0.07/0.10 & 6/6 & 0 & 18.2 \\
P13 & 28/M & 3/7 & 5 & 2 & 0.19 & 0.07/0.12 & 6/6 & 1 & 10.2 \\
\midrule
\textbf{Mean} & 28.1 & 2.7/3.1 & 5.4 & 4.9 & 0.17 & 0.09/0.08 & 100\% & 0.8 & 13.9 \\
\textbf{SD}   & \phantom{0}5.0 & 1.7/2.0 & 1.0 & 1.9 & 0.04 & 0.03/0.03 & --    & 1.0 & \phantom{0}3.3 \\
\bottomrule
\end{tabular}
\end{table}

\subsection{Procedure}
Each session began with informed consent, a background questionnaire, and a pre-study SSQ, followed by task instructions and one practice trial. Participants then completed six payload transportation trials in a fixed order: three with a Board (X: 0.07 m, Y: 0.60 m) and three with a PVC Tube (X: 0.03 m, Y: 0.60 m). In each trial, participants mounted the payload, captured and confirmed an image for upload, and issued task commands through the AR interface. During autonomous navigation to a goal 2.7 m away, the AR interface provided real-time status feedback, including navigation progress and goal arrival. After completing all trials, participants completed the post-study SSQ, NASA-TLX, SUS, TAM, and a post-study feedback questionnaire.

\subsection{Task Performance}
\textbf{Metrics.} We evaluate four objective metrics: VLM estimation error (\textbf{Error}, $\mathbf{Error}_x$, and $\mathbf{Error}_y$), averaged over the six formal trials; success rate (\textbf{SR}), the percentage of trials in which the robot reaches the goal; collision count (\textbf{CT}), the total number of robot or payload collisions across the six trials; and total completion time (\textbf{Time}), the total duration of the practice and six formal trials.

\textbf{Results.} As shown in Table \ref{tab:4}, all 13 participants completed all six trials successfully (SR = 100\%, 78/78). Participants experienced $0.8 \pm 1.0$ collisions across six trials on average (0.13 per trial), with seven participants completing all trials without collision. The VLM estimation error from user-captured images was $0.17 \pm 0.04$ m ($\mathrm{Error}_x=0.09$ m, $\mathrm{Error}_y=0.08$ m), with variation across participants (0.11--0.23 m) because of differences in image quality and capture viewpoints. The seven trials took $13.9 \pm 3.3$ min on average, approximately 2 min per trial, with most time spent on payload placement, image capture, and VLM response.
\subsection{Subjective Results}
\begin{figure}[t]
\centering
\begin{subfigure}[t]{0.525\columnwidth}
  \centering
  \includegraphics[width=\linewidth]{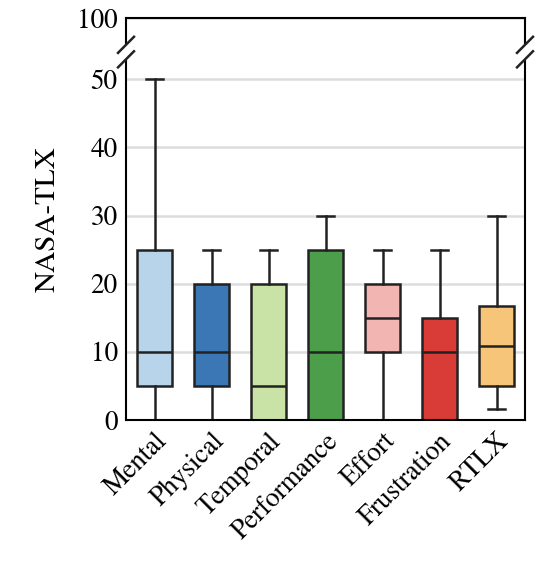}
  \caption{NASA-TLX workload scores.}
  \label{fig:6}
\end{subfigure}\hfill
\begin{subfigure}[t]{0.465\columnwidth}
  \centering
  \includegraphics[width=\linewidth]{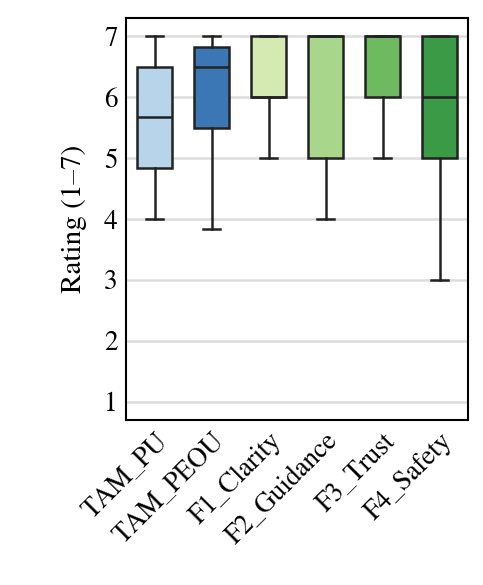}
  \caption{TAM and feedback scores.}
  \label{fig:7}
\end{subfigure}
\caption{Subjective ratings ($N=13$): (a) NASA-TLX workload and (b) TAM and post-study feedback. Performance in (a) follows the original NASA-TLX scale \cite{hart1988development}, where higher scores indicate poorer performance and higher workload.}
\label{fig:subjective}
\end{figure}
\begin{table}[t]
\centering
\caption{Simulator sickness and usability ($N=13$).}%
\label{tab:5}
\small
\setlength{\tabcolsep}{3pt}
\renewcommand{\arraystretch}{1.12}
\begin{tabular*}{\columnwidth}{@{\extracolsep{\fill}}l c c@{}}
\toprule
\textbf{Measure} & \textbf{M $\pm$ SD} & \textbf{Mdn} \\
\midrule
\multicolumn{3}{@{}l}{\textit{Simulator Sickness Questionnaire (SSQ)}} \\
\quad Total score, pre  & \phantom{0}8.3 $\pm$ 15.1 & \phantom{0}0.0 \\
\quad Total score, post & \phantom{0}7.2 $\pm$ \phantom{0}7.6 & \phantom{0}3.7 \\
\addlinespace[2pt]
\multicolumn{3}{@{}l}{\textit{System Usability Scale (SUS)}} \\
\quad SUS score & 83.1 $\pm$ 10.6 & 82.5 \\
\bottomrule
\end{tabular*}
\end{table}

\subsubsection{Usability}
 We used the System Usability Scale (SUS)~\cite{brooke1996sus} to assess system usability. SUS consists of 10 five-point Likert items and yields a score from 0 to 100. Based on the benchmarks of Bangor et al.~\cite{bangor2009determining}, a score of 68 represents average usability, while scores above 80.3 correspond to an A grade (``excellent''). As shown in Table \ref{tab:5}, the system achieved a mean SUS score of $83.1 \pm 10.6$ (median = 82.5, range = 65--97.5), corresponding to an A grade. Eleven of 13 participants scored above 68, and eight were within the A-grade range. Despite most participants having never used with AR headsets (9/13) or robot operation (7/13), they rated the system as highly usable.
\subsubsection{Workload} 
We used NASA-TLX~\cite{hart1988development} to measure subjective workload and report the unweighted Raw TLX (RTLX)~\cite{hart2006nasa}, calculated as the mean of its six dimensions. As shown in Fig. \ref{fig:6}, the overall RTLX was $12.4 \pm 8.9$ (median = 10.8), with median scores at or below 15 for all dimensions. Temporal demand was the lowest (median = 5.0) and effort was the highest (median = 15.0). Overall, participants reported low workload, with user interaction primarily involving payload placement, image capture, and task commands, while navigation was performed autonomously.
\subsubsection{Acceptance} We used the Technology Acceptance Model (TAM)~\cite{davis1989perceived} to assess system acceptance, including Perceived Usefulness (PU) and Perceived Ease of Use (PEOU), each measured by six items on a 7-point Likert scale. We also included four system-specific items assessing AR status clarity (F1), instruction clarity (F2), trust in autonomous transportation (F3), perceived safety around the moving robot (F4). As shown in Fig. \ref{fig:7}, PU and PEOU achieved mean scores of $5.7 \pm 0.9$ and $6.1 \pm 1.0$, with good internal consistency (Cronbach's $\alpha=0.86$ and $0.95$). F1--F4 received consistently high ratings (means = 5.9--6.2), indicating positive perceptions of clarity, trust, and safety. %
\subsubsection{Simulator Sickness}
We used the Simulator Sickness Questionnaire (SSQ)~\cite{kennedy1993simulator} to assess discomfort associated with AR headset use. Participants completed the SSQ before and after the experiment. As shown in Table \ref{tab:5}, the mean TS was $8.3 \pm 15.1$ before and $7.2 \pm 7.6$ after the experiment. A Wilcoxon signed-rank test showed no significant difference between pre- and post-study scores ($p=0.82$). The post-study TS was within the ``minimal'' range (5--10)~\cite{kennedy2003configural}, and all participants scored below 20. Overall, AR headset use did not significantly increase simulator sickness, indicating that headset-related discomfort was minimal during system use.
\subsubsection{Summary} 
Overall, the four subjective measures showed consistently positive results: SUS reached an A grade, RTLX remained at the low end of the scale, both TAM dimensions approached 6 out of 7, and SSQ showed no significant increase after the experiment. Together with the 100\% task success rate, these results demonstrate the feasibility of the proposed system for payload transportation while requiring low user workload.
\section{CONCLUSION}
This paper presents an AR-Go2 integrated payload transportation system that incorporates users into the perception loop to complement perception in the robot's blind spots. The VLM module uses the robot as a scale reference to estimate payload geometry from user-captured images, and an RL-trained load-aware navigation policy uses the estimated geometry to autonomously navigate with different payloads. Technical experiments show that the scale reference reduces estimation error and that our navigation method substantially outperforms footprint-inflation baselines in both simulation and real-world environments, achieving success rates within 5 percentage points of the ground-truth upper bound. A user study with 13 participants further demonstrates the effectiveness and usability of the system, with all 78 trials completed successfully, high usability (SUS = 83.1), and low workload (RTLX = 12.4).

Our approach also has several limitations that motivate our future research. First, this study focuses on demonstrating end-to-end feasibility with a single AR interaction design. Based on participant feedback, future work will extend the interaction design, such as allowing users to specify navigation goals in AR, and systematically compare different interaction methods to identify effective human-robot collaboration strategies for payload transportation. Second, we will evaluate the proposed system in more complex and realistic unstructured environments by expanding the range of payload types and sizes and recruiting participants from more diverse backgrounds and age groups. At last, VLM-based geometry estimation still has an average error of about 0.2~m and relies on cloud inference. Future work will fine-tune the VLM with robot--payload data and explore lightweight local models to improve accuracy and reduce latency.

\bibliographystyle{IEEEtran}
\bibliography{refs}

\end{document}